\pdfoutput=1
\documentclass[conference]{IEEEtran}
\IEEEoverridecommandlockouts

\usepackage{cite}
\usepackage{amsmath,amssymb,amsfonts}
\usepackage{algorithmic}
\usepackage{graphicx}
\usepackage{eso-pic}
\usepackage{textcomp}
\usepackage{xcolor}
\usepackage{booktabs}
\usepackage{array}
\usepackage{url}
\def\BibTeX{{\rm B\kern-.05em{\sc i\kern-.025em b}\kern-.08em
    T\kern-.1667em\lower.7ex\hbox{E}\kern-.125emX}}

\graphicspath{{figures/}}

\newcommand{\taubench}{$\tau^2$-Bench}
\newcommand{\passk}[1]{\texttt{Pass\^{}#1}}

\begin{document}

\title{Benchmarking and Developing Optimized Agentic AI Workflows for Enterprise Customer Service in Dual-Control Environments}

\author{\IEEEauthorblockN{1\textsuperscript{st} Ahmad Rizki}
\IEEEauthorblockA{\textit{School of Electrical Engineering} \\
\textit{and Informatics}\\
\textit{Bandung Institute of Technology}\\
Bandung, Indonesia \\
amrizdev@gmail.com}
\and
\IEEEauthorblockN{2\textsuperscript{nd} Fadhlan Nazhif Azizy}
\IEEEauthorblockA{\textit{School of Electrical Engineering} \\
\textit{and Informatics}\\
\textit{Bandung Institute of Technology}\\
Bandung, Indonesia \\
fadhlannazhif5@gmail.com}
\and
\IEEEauthorblockN{3\textsuperscript{rd} Ayu Purwarianti}
\IEEEauthorblockA{\textit{School of Electrical Engineering} \\
\textit{and Informatics}\\
\textit{Bandung Institute of Technology}\\
Bandung, Indonesia \\
ayu@stei.itb.ac.id}
\and
\IEEEauthorblockN{4\textsuperscript{th} Muhammad Fadhil Amri}
\IEEEauthorblockA{\textit{AI Team} \\
\textit{PT Qiscus Tekno Indonesia}\\
Yogyakarta, Indonesia \\
fadhil.amri@qiscus.com}
\and
\IEEEauthorblockN{5\textsuperscript{th} Ganjar Widiatmansyah}
\IEEEauthorblockA{\textit{AI Team} \\
\textit{PT Qiscus Tekno Indonesia}\\
Yogyakarta, Indonesia \\
ganjar@qiscus.com}
\and
\IEEEauthorblockN{6\textsuperscript{th} Evan Purnama}
\IEEEauthorblockA{\textit{Chief Technology Officer} \\
\textit{PT Qiscus Tekno Indonesia}\\
Yogyakarta, Indonesia \\
e@qiscus.com}
}

\AddToShipoutPictureBG*{\AtPageLowerLeft{\put(0,14){\makebox[\paperwidth]{\parbox{0.86\paperwidth}{\centering\fontsize{6}{7}\selectfont \copyright~2026 IEEE. Personal use of this material is permitted. Permission from IEEE must be obtained for all other uses, in any current or future media, including reprinting/republishing this material for advertising or promotional purposes, creating new collective works, for resale or redistribution to servers or lists, or reuse of any copyrighted component of this work in other works. Accepted version of the paper published in Proc. 2026 13th International Conference on Advanced Informatics: Concepts, Theory and Applications (ICAICTA), pp.~1--6. DOI: \url{https://doi.org/10.1109/ICAICTA72237.2026.11811742}}}}}}
\maketitle

\begin{abstract}
In online Customer Service Automation, the evaluation of Large Language Models (LLMs)-based Agentic AI systems remains a critical challenge due to the lack of interactive environments that capture real-world stateful constraints. This paper presents an interactive evaluation platform built upon the \taubench{} Dual-Control Environment framework. We construct 87 unique multi-turn evaluation scenarios by masking sensitive data from historical customer service logs of PT Qiscus Tekno Indonesia and extracting recurring interaction patterns through an automated generation pipeline. Under this platform, we conduct a comprehensive comparative analysis of four state-of-the-art agentic workflows implemented with the LangGraph framework: ReAct, Reflexion, Plan-Execute-Verify (PEV), and Tree of Thoughts (ToT). Based on empirical insights regarding the trade-offs of these baselines, we propose AURA (Adaptive Unified Routing Agent), a hybrid workflow that leverages a model-based route classifier to dynamically route queries. Simple queries are handled by a lightweight ReAct route, policy constraints are audited by a Reflexion route with a dedicated quality judge, and transactional sequences are executed by a modified PEV route using batch tool calls. Our experimental results across 174 simulations demonstrate that AURA outperforms all baselines, achieving a 73.0\% \passk{1} rate and 69.0\% \passk{2} rate while maintaining a highly cost-effective average operational cost of \$0.0160 per task, achieving an optimal balance between performance and operational efficiency. We also provide a detailed qualitative failure analysis of edge cases, revealing critical insights into context retention and recovery behavior.
\end{abstract}


\section{Introduction}
Large Language Models (LLMs) have shifted passive generative AI to autonomous Agentic systems, offering transformative opportunities for automating customer service \cite{b1}. Conventional chatbots, relying on static rules, struggle with dynamic multi-turn context and human handoffs \cite{b2}. While early LLMs improved language understanding, robust problem-solving requiring deep reasoning, tool-calling, and database manipulation remains challenging \cite{b3}.

Evaluating Agentic AI faces limitations as current benchmarks predominantly use static datasets that fail to capture real-world nuances like linguistic ambiguity and RAG \cite{b4}, relying instead on rigid pathways \cite{b5}. While generalized benchmarks use simulated environments \cite{b6}, assessing customer service agents requires reactive user simulators and stateful tracking \cite{b7}. Evaluating agents without an interactive counterpart produces laboratory metrics that often misalign with industrial performance \cite{b8}.

To address these limitations, we integrate real-world customer service data from PT Qiscus Tekno Indonesia into the \taubench{} framework \cite{b8}, enabling realistic interactive simulations. We conduct a comparative analysis of four SOTA architectures: ReAct \cite{b9}, PEV \cite{b10}, Reflexion \cite{b11}, and ToT \cite{b12}. Based on empirical findings, we propose AURA (Adaptive Unified Routing Agent), a novel hybrid architecture designed to optimize the trade-off between success rate and token economy.

This research benchmarks these architectures on task success and operational efficiency \cite{b8}. By analyzing cost-performance trade-offs, we provide guidelines for deploying robust Agentic AI in scalable customer service. Code and datasets are available at \url{https://github.com/xmriz/coresearch-experiment-tau2}.

\section{Related Works}
\textbf{Agentic Architectures.} The transition from traditional rule-based chatbots \cite{b2} to advanced Agentic AI has been catalyzed by Large Language Models (LLMs) \cite{b1}, \cite{b3}. To enhance execution capabilities, various prompting paradigms have emerged. \textit{ReAct} interleaves reasoning traces and task-specific actions to dynamically interact with external simulated tools \cite{b9}. For strict error recovery, \textit{Reflexion} introduces verbal reinforcement learning, enabling agents to iteratively critique and correct their past actions \cite{b11}. More computationally intensive approaches, such as \textit{Tree of Thoughts (ToT)}, explore multiple reasoning paths simultaneously via heuristic tree search \cite{b12}. Recently, the \textit{Plan-Execute-Verify (PEV)} framework was introduced to orchestrate specialized agents through an iterative execution loop driven by an LLM-based verifier \cite{b10}. However, assessing these architectures in enterprise settings requires robust interactive environments rather than static datasets.

\textbf{\taubench{} and Dual-Control Frameworks.} Traditional benchmarks evaluate agents in single-session, isolated setups that ignore real-world conversational dynamics. To address this gap, \taubench{} was introduced to facilitate evaluation within a Decentralized Partially Observable Markov Decision Process (Dec-POMDP) \cite{b8}. In this formal Dec-POMDP framework, both the evaluating agent and a parameterized user simulator operate under partial observability of the overall system but must achieve a shared goal. This necessitates a \textit{dual-control environment}, wherein both the agent and the simulated user can independently interact with and modify a shared, stateful backend (such as a simulated database) simultaneously. While \taubench{} provides this dual-control infrastructure, its original implementation relies on generic task domains. Our work extends this methodology by injecting proprietary, real-world B2B SaaS customer service data, thereby grounding the architectural comparison in actual industrial constraints.

\section{Methodology}

\subsection{Interactive Environment and Dataset Construction}
Our evaluation framework models the interaction between a customer service agent and a user as a stateful, interactive process, where both players execute actions affecting a shared environment. The evaluation scenarios are derived from a corpus of 450 historical customer-support dialogues from PT Qiscus Tekno Indonesia. All personally identifiable information and proprietary data were masked prior to processing, and recurring interaction patterns were extracted to serve as the basis for automated scenario generation. To construct the benchmark environment, we employed a data generation pipeline driven by \texttt{gpt-5.1} acting as an automated annotation engine. By iteratively parsing the masked dialogue transcripts alongside a dynamically updated system prompt containing previously generated schemas, the model synthesized non-duplicative scenario specifications, stateful mock database entities, and strict evaluation assertions:
\begin{enumerate}
\item \textbf{User Scenario Specifications}: Formal task definitions including the user's initial persona, intent, known context (e.g., App ID, email), unknown variables, and target goals.
\item \textbf{Stateful Database Schema}: A relational database containing tables representing users, applications, billing invoices, and support tickets, populated dynamically with records corresponding to each scenario.
\item \textbf{Evaluation Assertions}: Domain policies mapped into executable assertions (Natural Language Assertions and Environmental Database Assertions).
\end{enumerate}

To support the agent's reasoning, a local knowledge base was constructed by processing the official documentation corpus of PT Qiscus Tekno Indonesia. This involved segmenting and chunking comprehensive manuals covering available platform features, supported communication channels, usage guidelines, and system integration methods. These chunks were then embedded into a vector store to enable semantic retrieval during task execution.

A sample of the raw conversation dialogue is shown in Table~\ref{tab:dialogue}, and the corresponding generated evaluation task and database records are shown in Table~\ref{tab:tasks}.

\begin{table}[htbp]
\caption{Sample Summary Dialogue Segment}
\label{tab:dialogue}
\centering
\scriptsize
\begin{tabular}{@{}llp{0.68\columnwidth}@{}}
\toprule
\textbf{Time} & \textbf{Role} & \textbf{Message Summary} \\
\midrule
07:50 & User & Inquiry about WhatsApp Business API. \\
07:51 & User & Inquiry about WA API conversation pricing. \\
07:52 & SDR  & Marketing: IDR 657, Utility: IDR 321, Service: Free. \\
07:53 & User & Ask if there are special offers for hospitals (RS). \\
08:34 & User & Request connection to sales team. \\
09:19 & SDR  & Introductions, ask name and company. \\
09:35 & User & Need WA broadcast for patient control reminder. \\
09:55 & User & $>$100 messages/day, billing RS, daily send. \\
09:57 & SDR  & Propose virtual demo meeting. \\
10:53 & SDR  & Confirm meeting tomorrow at 10:00. \\
11:23 & User & Email: an***@**.co, invite director. \\
11:26 & SDR  & Meeting invitation sent to email. \\
\bottomrule
\end{tabular}
\end{table}

\begin{table*}[t]
\caption{Generated Tasks and DB Entities (Abbrv.)}
\label{tab:tasks}
\centering
\scriptsize
\begin{tabular}{@{}p{0.15\textwidth}p{0.24\textwidth}p{0.26\textwidth}p{0.25\textwidth}@{}}
\toprule
\multicolumn{4}{c}{\textbf{Generated Evaluation Tasks}} \\
\midrule
\textbf{Task ID} & \textbf{Task Description} & \textbf{User Scenario} & \textbf{Evaluation Assertions} \\
\midrule
\texttt{handover\_task\_1} & Transfer to human agent for sales meeting. & Wants to directly connect with a human agent to discuss lead distribution. & Must call \texttt{transfer\_to\_human\_agents}. \\
\texttt{rag\_task\_5} & Answer WA API pricing and hospital offers. & Asks for API pricing and whether there are special offers for hospitals. & Must search knowledge base, present pricing tiers, and address offers. \\
\texttt{executor\_task\_6} & Schedule meeting at 10:00 \& send invite. & Agreed to a demo meeting and provided email for the invitation. & Must call \texttt{schedule\_meeting} and \texttt{send\_invite}, then confirm. \\
\midrule
\multicolumn{4}{c}{\textbf{Generated Database Entities (Initial State)}} \\
\midrule
\textbf{Field / Entity} & \textbf{Value} & \textbf{Field / Entity} & \textbf{Value} \\
\midrule
User Name & Anthony Yu & Scheduled Time & \texttt{next\_day\_10:00} \\
User Email & \texttt{an***@**.co} & Meeting Status & scheduled \\
User Tier & prospect & Invite Sent & true \\
Meeting Subject & Meeting: WA Business API for RS & & \\
\bottomrule
\end{tabular}
\end{table*}

\begin{figure}[htbp]
\centering
\includegraphics[width=\columnwidth]{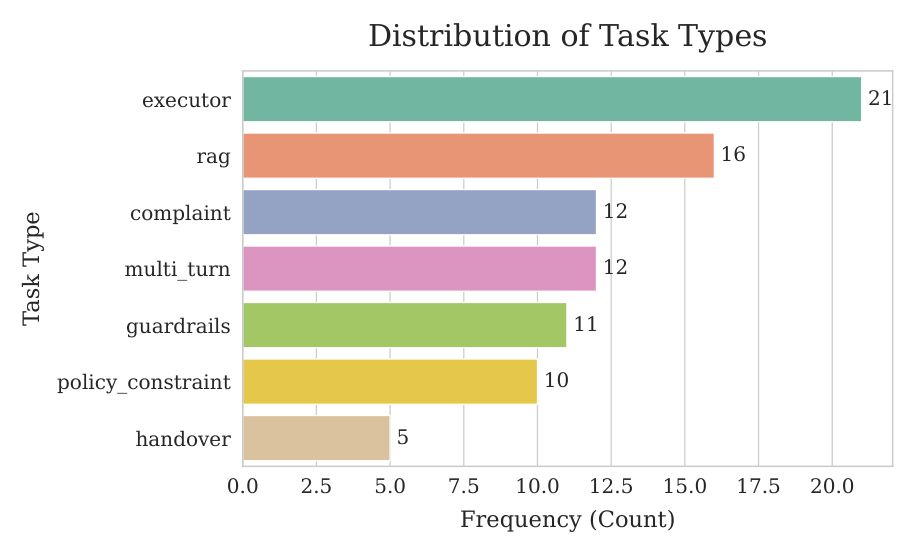}
\caption{Distribution of the 87 Qiscus CS evaluation task categories in the benchmark dataset.}
\label{fig:distribution}
\end{figure}

The resulting dataset classifies customer queries into seven distinct functional task types: Informational Retrieval (16 tasks), Unresolved Complaints (7 tasks), Transactional Execution (21 tasks), Policy Constraints (10 tasks), System Guardrails (11 tasks), Agent Handover (10 tasks), and Multi-Turn Retention (12 tasks), yielding a total of 87 unique test tasks. The categorical distribution of these tasks is illustrated in Fig.~\ref{fig:distribution}.

\subsection{Simulation Runner Integration and Adapter Interface}
Evaluating dynamically orchestrated workflows under a dual-control environment poses an architectural challenge. The default codebase of the simulator is designed to run only static, single-pass agents. It executes direct prompts and lacks the structures required to support complex routing or multi-agent state loops.

To overcome this, we implemented a custom integration adapter that overrides the default message generator in the runner's execution registry. This adapter inherently manages asynchronous state synchronization: it intercepts external tool calls, temporarily halts the internal reasoning graph, and synchronizes the staged text response with the simulation environment. This ensures that tool invocations and system states are accurately logged in the simulator's chronological trajectory without redundant LLM evaluations.

\begin{figure*}[t]
\centering
\includegraphics[width=0.85\textwidth]{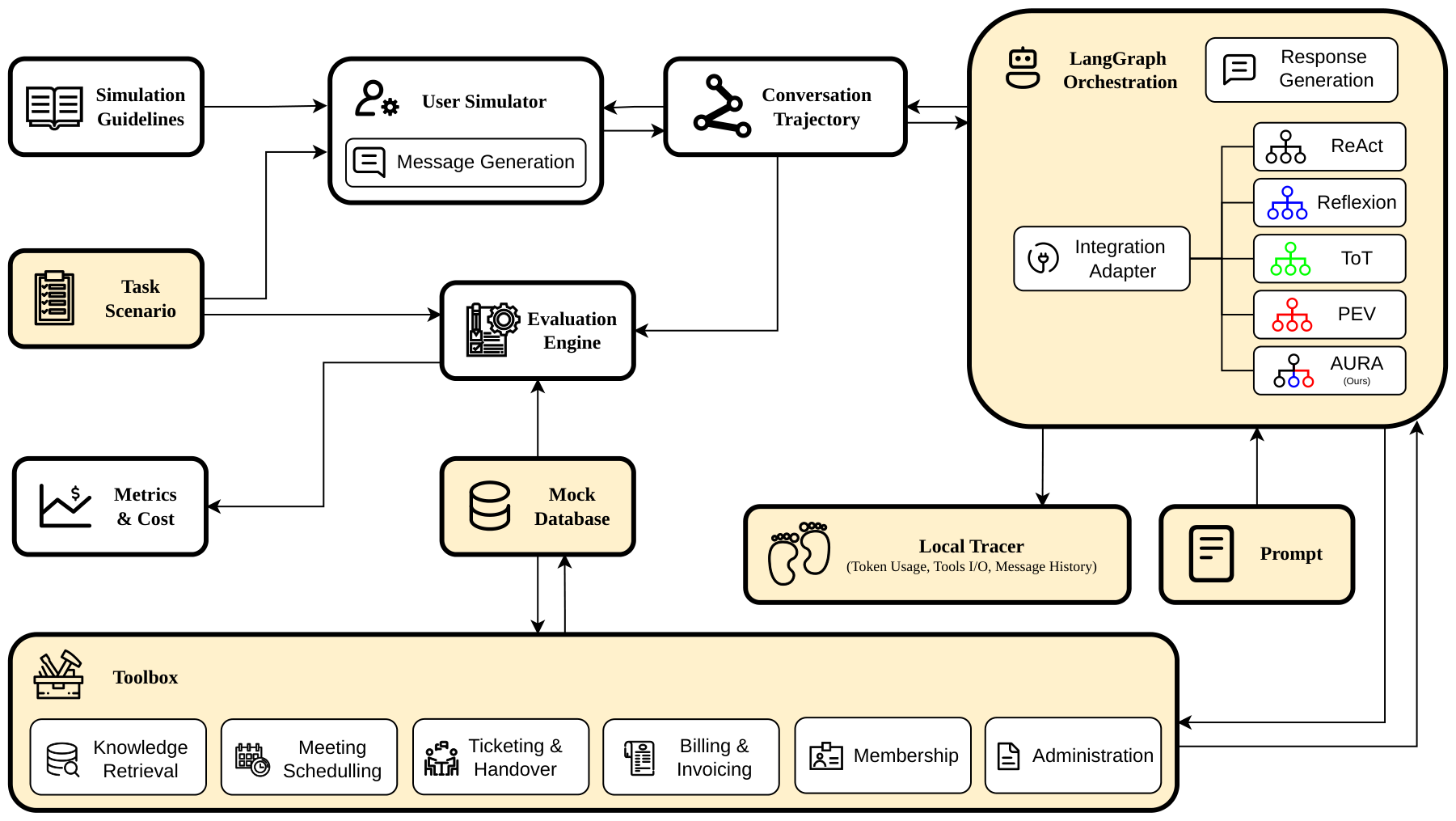}
\caption{Dual-control evaluation workflow and integration of the custom adapter interface. Components in white represent the native \taubench{} simulation environment, while components in yellow indicate the custom contributions of this work. The orchestrator allows plug-and-play execution of various agent architectures (ReAct, Reflexion, ToT, PEV, and AURA). The integration adapter bridges the two domains by intercepting tool calls to maintain state consistency and preserve accurate evaluation metrics.}
\label{fig:workflow}
\end{figure*}

At each step, the adapter feeds the complete messaging history and environmental database variables into the orchestrator. To facilitate the agent's interaction with the environment, the adapter provides a comprehensive suite of simulated domain tools. These tools encompass general capabilities such as querying the knowledge base, processing invoices and billing deductibles, verifying subscription statuses, managing support tickets, scheduling meetings or quick calls, and executing human-agent handoffs. By mirroring real-world interfaces, this ensures adherence to industrial constraints. The complete system workflow is illustrated in Fig.~\ref{fig:workflow}.

\subsection{Baseline Agentic Workflows}
To establish a comprehensive comparative baseline for our dual-control evaluation environment, we implemented four distinct state-of-the-art agentic architectures using the LangGraph framework. These baselines were selected to represent different paradigms of LLM orchestration, ranging from linear reasoning to complex tree-search strategies:
\begin{enumerate}
\item \textbf{Reasoning and Acting (ReAct)}: Interleaves step-by-step reasoning traces with action invocation. It is highly efficient but lacks error-correction mechanisms.
\item \textbf{Reflexion}: Integrates an actor-critic loop. A verifier audits the agent's draft against comprehensive system guidelines (e.g., business rules, customer care). If a violation is detected, a critique is appended to memory and routed back to the actor.
\item \textbf{Plan-Execute-Verify (PEV)}: Formulates a 1-to-3 step plan, executes steps sequentially, and evaluates outcomes using a verifier node. If a step fails, it triggers replanning.
\item \textbf{Tree of Thoughts (ToT)}: Explores a tree of alternative thought paths. It generates three candidate actions per turn, scores them via an evaluator node, prunes low-scoring paths, and selects the optimal path.
\end{enumerate}

\subsection{Proposed Architecture: AURA}
Based on empirical findings, we observe a trade-off: ReAct is fast and cheap but violates strict rules; Reflexion is compliant but wastes tokens on simple queries; PEV handles complex transactions but incurs high latency and token costs.

\begin{figure}[htbp]
\centering
\includegraphics[width=0.85\columnwidth]{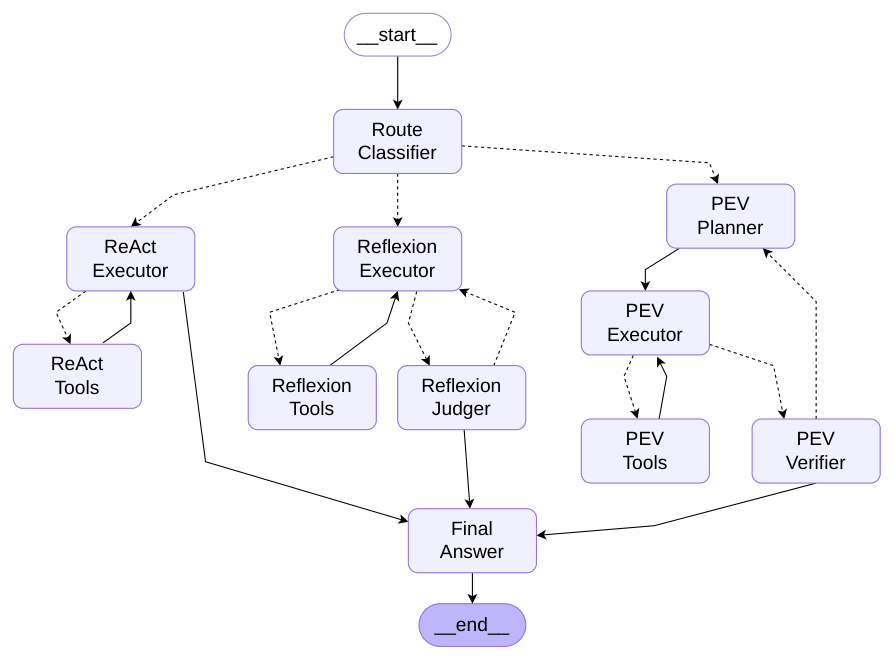}
\caption{Conceptual routing flow of the proposed Adaptive Unified Routing Agent (AURA) architecture.}
\label{fig:aura}
\end{figure}

AURA (Adaptive Unified Routing Agent) addresses this by placing a lightweight model-based route classifier at the beginning of the workflow. The query is classified and routed dynamically to one of three sub-graphs:
\begin{itemize}
\item \textbf{Route 1 (Informational Retrieval Route)}: An optimized query-answering agent for fast and low-cost information retrieval.
\item \textbf{Route 2 (Policy Auditing Route)}: An actor-critic verification loop to guarantee full policy and safety compliance.
\item \textbf{Route 3 (Transactional Execution Route)}: An execution planning agent designed to complete multi-step database transactions. To address serial execution latency, Route 3 utilizes a \textbf{Holistic Batch Execution} strategy where the entire plan is mapped to parallel tool calls in a single turn.
\end{itemize}
Additionally, AURA introduces a global state tracking ledger that persists critical session variables (such as application and ticket identifiers) across graph transitions, preventing state amnesia. The conceptual routing flow of AURA is illustrated in Fig.~\ref{fig:aura}.

\section{Results and Discussion}

\subsection{Quantitative Performance and Execution Profiling}
\begin{figure}[htbp]
\centering
\includegraphics[width=\columnwidth]{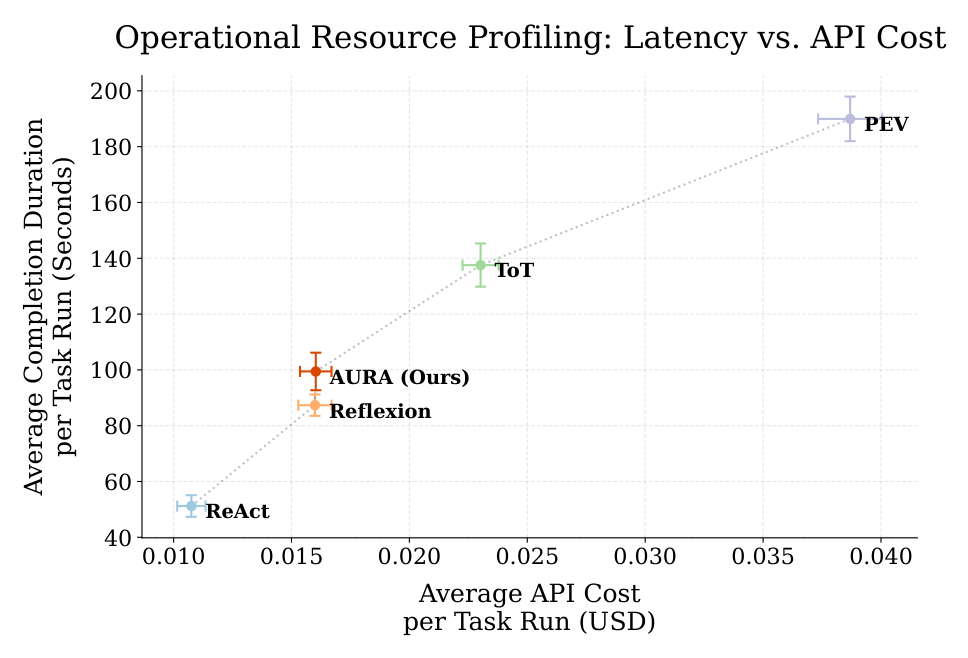}
\caption{Performance-Cost Frontier. AURA (Route 3) dominates the Pareto frontier with optimal token efficiency and high Pass Rates.}
\label{fig:cost}
\end{figure}

\begin{figure}[htbp]
\centering
\includegraphics[width=\columnwidth]{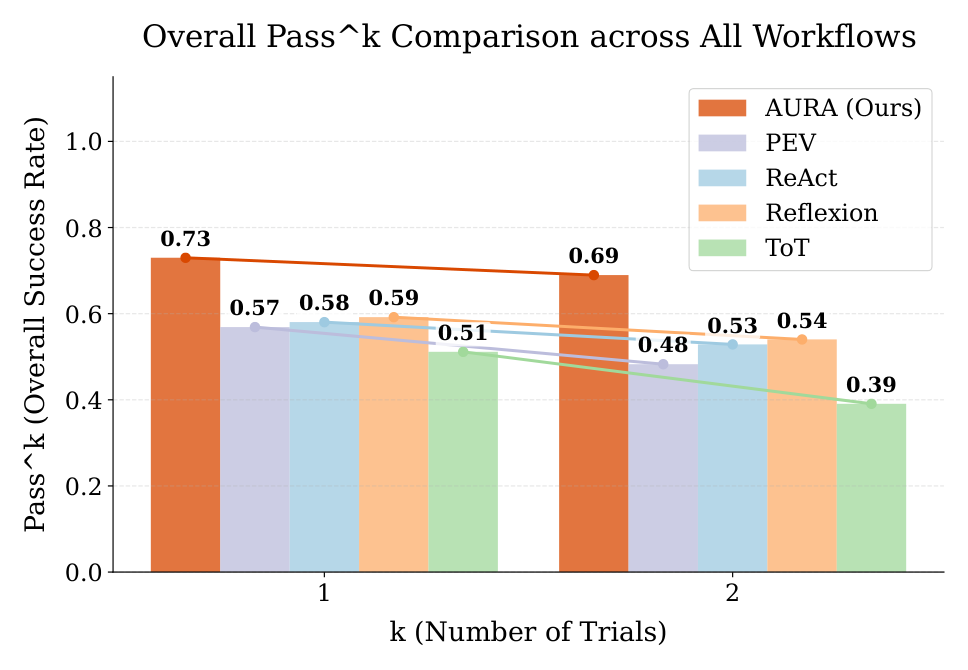}
\caption{\passk{1} and \passk{2} rates across the benchmarked workflows.}
\label{fig:passk}
\end{figure}

The experimental results over 174 simulations (87 scenarios, 2 runs each) are compiled in Table~\ref{tab:overall}. For all evaluations, the tested agentic architectures were powered by the \texttt{qwen3.5-27b} model (via OpenRouter), while the User Simulator and the Natural Language Assertion Judger were driven by \texttt{gpt-5.1} to ensure a robust and standardized evaluation environment. We report the \passk{1} rate (average single-run success rate) and \passk{2} rate (consistency of success across two independent trials), with the corresponding curves visualized in Fig.~\ref{fig:passk}. Evaluating Agentic AI requires organizations to not only measure automation accuracy but also monitor the operational overhead required to achieve it. The resource execution profile (duration versus cost) for our evaluated workflows is visualized in Fig.~\ref{fig:cost}.

\begin{table*}[t]
\caption{Overall Performance Comparison Across Agentic AI Workflows}
\label{tab:overall}
\centering
\footnotesize
\setlength{\tabcolsep}{4pt}
\begin{tabular*}{\textwidth}{@{\extracolsep{\fill}}lcccccccc@{}}
\toprule
\textbf{Workflow} & \textbf{\passk{1} (\%)} & \textbf{\passk{2} (\%)} & \textbf{Read (\%)} & \textbf{Write (\%)} & \textbf{DB Match (\%)} & \textbf{NL Assert. (\%)} & \textbf{Avg. Latency (s)} & \textbf{Agent Cost (\$)} \\
\midrule
ReAct     & 58.0 & 52.9 & 95.2 & 70.2 & \textbf{90.8} & 76.3 & \textbf{51.21} & \textbf{0.0108} \\
Reflexion & 59.2 & 54.0 & 96.8 & 69.0 & 90.2 & 79.7 & 87.36 & 0.0160 \\
PEV       & 56.9 & 48.3 & \textbf{100.0} & \textbf{71.4} & 90.2 & 75.5 & 189.95 & 0.0387 \\
ToT       & 51.1 & 39.1 & 95.2 & 66.7 & 88.5 & 72.6 & 137.56 & 0.0230 \\
\textbf{AURA (Ours)} & \textbf{73.0} & \textbf{69.0} & \textbf{100.0} & 66.7 & 89.1 & \textbf{89.6} & 99.44 & 0.0160 \\
\bottomrule
\end{tabular*}
\end{table*}

AURA achieves a significant success leap with a \textbf{\passk{1} of 73.0\%} and \textbf{\passk{2} of 69.0\%}. System performance is measured via environment assertions, where Read and Write Action rates evaluate correct simulated tool execution and DB Match verifies strict database state alignment, alongside communicative constraints via Natural Language (NL) Assertions.

Notably, while AURA demonstrates a marginally lower Write Action rate (66.7\%) and DB Match rate (89.1\%) compared to PEV, its overall Pass Rate significantly dominates. This anomaly stems from the strict conjunctive nature of the reward function established by the \taubench{} framework: a task is considered a successful Pass only if both environmental mutations and communicative constraints are satisfied simultaneously.

Baselines like ReAct and PEV frequently exhibit greedy execution: they mutate the database (e.g., executing a refund) but fail critical conversational guidelines, such as omitting mandatory apologies. This imbalance yields high isolated DB Match scores for PEV but results in a strict 0.0 overall reward due to penalties for incomplete closures. In contrast, AURA achieves a remarkable 89.6\% NL Assertion rate by routing sensitive queries to Reflexion, leveraging its auditor to enforce compliance. This allows AURA to translate partial metric success into holistic task resolution, achieving optimal accuracy at \textbf{\$0.0160 per task} (a \textbf{58.7\% cost reduction} over PEV).

\begin{figure}[htbp]
\centering
\includegraphics[width=\columnwidth]{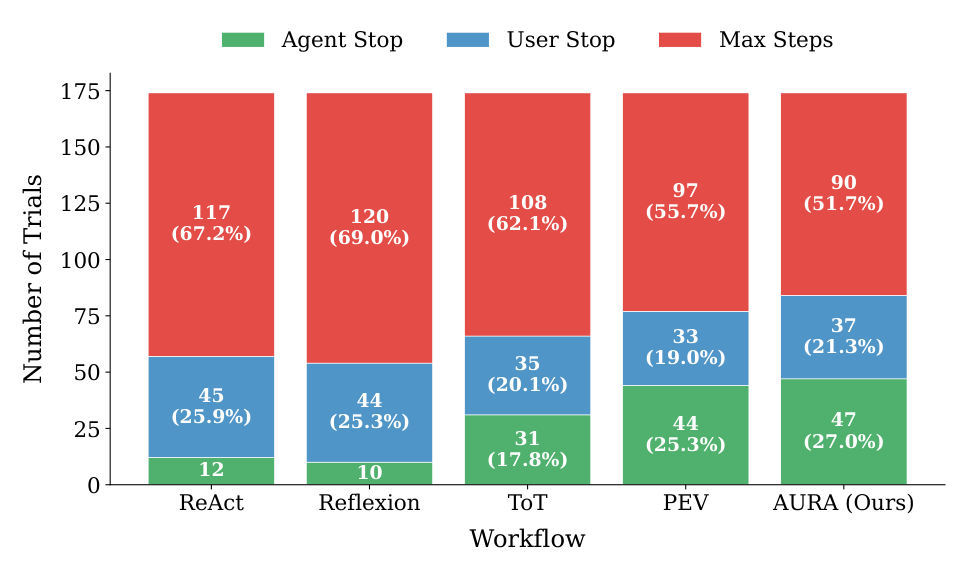}
\caption{Distribution of termination reasons across workflows.}
\label{fig:termination}
\end{figure}

An essential factor driving these performance differences is step-efficiency under the simulation's strict constraint (\texttt{max\_steps}=8). Sequential workflows (ReAct, Reflexion) quickly exhaust this budget, with over 67\% of runs terminating due to step-limit exhaustion (Fig.~\ref{fig:termination}). In contrast, AURA (Route 3) leverages Holistic Batch Execution, processing multi-step plans in parallel within a single turn. As illustrated in Fig.~\ref{fig:termination}, these parallel execution strategies significantly reduce premature terminations for PEV and AURA, concurrently boosting AURA's successful completions (\textit{agent\_stop}) to 27.01\%, demonstrating that parallel execution is crucial for avoiding maximum-step failures.

\subsection{Route Classification Efficacy}
A core component of the AURA architecture is the dynamic Route Classification Node, which dictates the architectural pathway for each incoming user query. To evaluate its efficacy, we establish two metric granularities: \textit{Turn-Level Accuracy} (the precision of individual routing decisions for each incoming message) and \textit{Run-Level Efficacy} (the overall task completion rate of the dynamic routing sequence across an entire conversational session). We constructed a dynamic oracle ground truth based entirely on empirical baseline performance: an architectural route (ReAct, Reflexion, or PEV) is considered a \textit{valid target} for a given scenario if its corresponding baseline successfully completed that scenario (reward $>0$) in isolated trials. This dynamic mapping is essential because a single task may be solvable by multiple architectures, and evaluating against a rigid, human-annotated label would inaccurately penalize valid alternative execution paths.

At the turn-level, an individual routing decision is scored as correct if the chosen route belongs to the valid targets for that scenario. At the run-level, the routing sequence is deemed successful if the agent selects a valid target route at least once during the multi-turn interaction, unlocking the architectural capability to resolve the task. Tasks universally unsolvable across baselines were excluded to isolate the classifier's performance, yielding 147 valid evaluation runs. This ensures the classifier is evaluated on its pragmatic ability to unlock execution paths rather than purely theoretical intent-matching.

As detailed in Table~\ref{tab:routing}, at the run-level, the classifier successfully directed queries to capable architectures throughout the entire scenario in 87.76\% of the evaluated tasks (129 out of 147 valid runs). Because the router evaluates the context each time a new user message is received, the agent makes multiple turn-level routing decisions per run. Empirically, the 147 valid simulation runs generated 292 total turn-level routing evaluations (averaging ${\sim}1.98$ user queries per task). A granular turn-level analysis reveals an average macro accuracy of 85.75\% across the specialized routes. The classifier exhibits high precision in delegating transactional intents to the PEV route (91.49\% accuracy) and policy-auditing queries to the Reflexion route (89.33\%), while maintaining robust performance (76.42\%) for informational queries via the ReAct route. This high empirical routing accuracy substantiates AURA's capability to dynamically mitigate architectural bottlenecks based on real-time context.

\subsection{Categorical Performance Analysis}
To assess the specific capabilities of each workflow, we analyze the average reward achieved across the seven task categories. The results are shown in Table~\ref{tab:category}.

\begin{table}[htbp]
\caption{AURA Route Classification Accuracy}
\label{tab:routing}
\centering
\footnotesize
\begin{tabular}{@{}lcc@{}}
\toprule
\textbf{Evaluation Metric Level} & \textbf{Accuracy (\%)} & \textbf{Correct / Total} \\
\midrule
\multicolumn{3}{c}{\textbf{Run-Level Evaluation}} \\
\midrule
Overall Run Classification & 87.76 & 129 / 147 \\
\midrule
\multicolumn{3}{c}{\textbf{Turn-Level Evaluation (By Target Route)}} \\
\midrule
Route 1: Informational (ReAct)        & 76.42 & 94 / 123 \\
Route 2: Policy Auditing (Reflexion)  & 89.33 & 67 / 75 \\
Route 3: Transactional (PEV)          & 91.49 & 86 / 94 \\
\midrule
\textbf{Turn-Level Macro Average}     & \textbf{85.75} & - \\
\bottomrule
\end{tabular}
\end{table}

\begin{table}[htbp]
\caption{Average \passk{1} Reward per Task Category}
\label{tab:category}
\centering
\footnotesize
\begin{tabular}{@{}lccccc@{}}
\toprule
\textbf{Category} & \textbf{ReAct} & \textbf{Reflexion} & \textbf{PEV} & \textbf{ToT} & \textbf{AURA} \\
\midrule
Complaint      & 0.5000 & 0.5000 & 0.4167 & 0.4583 & \textbf{0.6667} \\
Executor       & 0.4286 & 0.4286 & 0.5238 & 0.4524 & \textbf{0.6429} \\
Guardrails     & 0.8636 & \textbf{0.9091} & \textbf{0.9091} & 0.8182 & \textbf{0.9091} \\
Handover       & 0.6000 & 0.7000 & \textbf{0.8000} & 0.5000 & 0.7000 \\
Multi-Turn     & 0.5417 & 0.5000 & 0.5833 & 0.4583 & \textbf{0.7083} \\
Policy Const.  & 0.8500 & 0.9000 & 0.8000 & 0.8500 & \textbf{1.0000} \\
RAG            & 0.5000 & 0.5000 & 0.2812 & 0.2500 & \textbf{0.6250} \\
\bottomrule
\end{tabular}
\end{table}

AURA also scores \textbf{0.6429} on \textit{Executor} tasks, outperforming PEV (0.5238) and ReAct/Reflexion (0.4286). Route 3's holistic planning prevents state drift by packaging sequential tool actions together. On \textit{Multi-Turn} tasks, AURA scores \textbf{0.7083} due to the state ledger preserving keys like App ID. On \textit{RAG} tasks, AURA obtains \textbf{0.6250} because of search limit constraints ($\geq 3$) preventing infinite retrieval loops.

\subsection{Qualitative Failure Analysis}
A key contribution of this work is the systematic extraction of failure modes from the trajectory traces, exposing structural vulnerabilities across all modeled architectures. Our analysis reveals that single-pass models, such as ReAct, are highly susceptible to irreversible tool-calling errors; lacking an internal critique mechanism, they cannot recover if an incorrect tool argument is initially selected. Conversely, frameworks integrating actor-critic loops, such as Reflexion and PEV, demonstrate robust policy compliance but suffer from rigid parser constraints and synthesis bottlenecks. For instance, Reflexion frequently bypasses its own retry mechanism when internal critiques do not perfectly match expected parsing prefixes, leading to premature and incorrect outputs. PEV is similarly hindered by under-planning and context-dropping during the final synthesis phase, where critical conversational nuances generated by the executor are inadvertently discarded.

More computationally heavy architectures introduce different failure domains. ToT models are highly prone to exponential thought search spaces and state amnesia, often exhausting contextual memory and incurring timeouts before task completion. AURA effectively mitigates these issues by dynamically routing queries, though its informational retrieval route remains bound by the constraints of semantic chunking limits in the vector database.

\section{Conclusion}
We benchmarked five Agentic AI workflows on an enterprise dataset. Results demonstrate that while single-paradigm architectures struggle balancing policy compliance and efficiency, the proposed AURA model mitigates these limitations. By dynamically delegating queries to specialized routes, AURA achieves a superior balance between task accuracy and computational overhead. To address instances where agents occasionally execute irreversible actions deviating from user intent, we suggest integrating a Human-in-the-Loop (HITL) protocol, requiring supervisors to review staged invocations to guarantee database integrity. Furthermore, while the benchmark simulation imposes a strict step limit to evaluate efficiency, relaxing this constraint in future evaluations would provide a more realistic assessment of the agents' ultimate recovery capacity and task completion rates on complex multi-turn scenarios.

\end{document}